\documentclass{article} % For LaTeX2e
\PassOptionsToPackage{table,dvipsnames}{xcolor}
\usepackage{iclr2025_conference,times}

\usepackage{amsmath,amsfonts,bm}

\def\eqref#1{equation~\ref{#1}}
\def\1{\bm{1}}

\def\va{{\bm{a}}}
\def\vb{{\bm{b}}}

\def\vd{{\bm{d}}}

\def\vg{{\bm{g}}}
\def\vh{{\bm{h}}}

\def\vm{{\bm{m}}}

\def\vs{{\bm{s}}}

\def\vu{{\bm{u}}}
\def\vv{{\bm{v}}}
\def\vw{{\bm{w}}}
\def\vx{{\bm{x}}}

\def\vz{{\bm{z}}}

\def\mB{{\bm{B}}}

\DeclareMathAlphabet{\mathsfit}{\encodingdefault}{\sfdefault}{m}{sl}
\SetMathAlphabet{\mathsfit}{bold}{\encodingdefault}{\sfdefault}{bx}{n}

\usepackage{hyperref}
\usepackage{url}

\usepackage{placeins}
\usepackage{graphicx}
\usepackage{caption}

\usepackage{bm}
\usepackage{mathrsfs}
\usepackage{booktabs}
\definecolor{Gray}{gray}{0.95}
\definecolor{Green}{rgb}{0.3, 0.73, 0.09}
\definecolor{Red}{rgb}{0.82, 0.1, 0.26}

\definecolor{darkgreen}{rgb}{0.0, 0.5, 0.0}

\title{\textsc{Evolution of Residual Populations in} \NoCaseChange{{\normalfont n}}\textsc{GPT}}

\iclrfinalcopy
\author{Ilya Loshchilov \& Boris Ginsburg \\
NVIDIA\\
\texttt{\{iloshchilov,bginsburg\}@nvidia.com} 
}

\begin{document}
\maketitle

\begin{abstract}
The normalized Transformer (nGPT) realizes hyperspherical representation learning by constraining model parameter vectors and activation vectors to the unit hypersphere. We extend the residual representation of each token from a single state to a population of states on this hypersphere. Borrowing the notation of Evolution Strategies, we view each layer as a generation in which \(\mu\) parent states produce \(\lambda\) offspring states. The forward pass can then be viewed as the evolution of an initial residual population through successive generations. We investigate the evolution of residual populations in hybrid nGPT MoE models with up to 7B total parameters. We also evaluate the trade-off between pretraining compute and loss with multiple passes through a block of intermediate layers. 
\end{abstract}

\section{Introduction}

The Normalized Transformer (nGPT) paper \citep{loshchilov2024ngpt} proposed a hyperspherical representation in which all activation vectors and parameter vectors that form matrices are normalized to unit norm. 
The authors suggested that nGPT implements an optimization algorithm where the initial sequence of tokens travels on the hypersphere by performing displacements driven by transformation blocks of each layer. 

Early work on residual networks explored wider channels, interacting
streams, and parallel transformations within residual blocks as ways
to improve performance
\citep{zagoruyko2016wide,targ2016resnet,xie2017aggregated}.
More recently, AltUp, the Hyper-Connections family, and Virtual
Width Networks have explored widening the state carried between
Transformer layers
\citep{baykal2023alternating,zhu2024hyper,xie2025mhc,
seed2025virtual,zhang2026xhc}. SiameseNorm and Multi-Gate Residuals
use a shared sublayer to update multiple streams
\citep{li2026siamesenorm,zheng2026multigate}. Qwen's Gated Residual
applies RMS normalization to each branch before combining them
through a learned gate \citep[Section~2.2]{qwen2026qwen38next}.
A four-branch version is used in Qwen4-35B-A3B
\citep{qwen2026qwen4a3b}. 

We propose to view the residual state of dimension $\mu d_{\text{model}}$ as a population of $d_{\text{model}}$-dimensional states. Borrowing the notation
of Evolution Strategies \citep{schwefel1981numerical,hansen2016cma}, we view each layer as a generation in which \(\mu\) parent states produce \(\lambda\) offspring states. We explore this view in our experiments with  hybrid nGPT MoE models. We introduce expert-specific reads and writes for MoE blocks. Each active expert is evaluated once per token, and its output is reused across the write proposals. In concurrent work, Reflection reported that Beam~2 maintains four unit-norm residual streams using an adaptation of mHC inspired by nGPT \citep{reflection2026beam2}. The announcement prompted us to
release the first version of this report the following day, earlier than planned.

\section{Evolution Strategies}

Sir Ronald Aylmer Fisher, the statistician and geneticist known for
Fisher information, used a geometric thought experiment to study
adaptation \citep{fisher1930genetical}. He represented
the current state and the optimum as points in an \(n\)-dimensional
trait space. The current state lies on a sphere of diameter \(d\)
centered at the optimum, at distance \(d/2\) from it. Fisher
considered mutations of fixed length \(r\) in random directions.
A mutation was beneficial if it moved the state inside the sphere,
closer to the optimum. For large \(n\), Fisher used \(d/\sqrt{n}\)
as a reference mutation length. The probability of improvement
depends on the ratio \(r/(d/\sqrt{n})\).

\citet{rastrigin1963world} illustrated random search
with the problem of tuning a lathe. At each trial, the settings
were perturbed simultaneously, and the new settings were retained
if they reduced the machining error. In the later terminology of
Evolution Strategies, this is a \((1+1)\) search. Rastrigin also
suggested adapting the sampling distribution to make changes that
had led to improvements more likely in subsequent trials.

Rechenberg and Schwefel used a similar principle in wind-tunnel
experiments, testing random changes to the parameters of
aerodynamic shapes. Rechenberg considered a strategy with \(\mu\)
parents producing one offspring \citep{rechenberg1973evolutionsstrategie}.
Schwefel studied the \((\mu+\lambda)\) and \((\mu,\lambda)\)
strategies, in which \(\mu\) parents produce \(\lambda\) offspring
per generation \citep{schwefel1981numerical}. Generating several
offspring in a generation also opened the possibility of evaluating
them in parallel.

A contemporary example is the Covariance Matrix Adaptation Evolution Strategy (CMA-ES), a 
derivative-free method for continuous optimization
\citep{hansen2001completely,hansen2016cma}. It maintains a Gaussian
search distribution and adapts it over successive generations.
At generation \(g\), it samples \(\lambda\) offspring independently
from
\[
    \bm{x}_{i}^{(g+1)}
    \sim \mathcal{N}(\bm{m}^{(g)},(\sigma^{(g)})^2\bm{C}^{(g)}),
    \qquad i=1,\ldots,\lambda,
\]
where \(\bm{m}^{(g)}\) is the mean, \(\sigma^{(g)}\) is the global
step size, and \(\bm{C}^{(g)}\) determines the shape of the search
distribution. The offspring are ranked by objective value. The
standard mean update recombines the best \(\mu\) offspring,
\begin{equation}
    \bm{m}^{(g+1)}
    = \sum_{i=1}^{\mu} w_i \bm{x}_{i:\lambda}^{(g+1)},
    \qquad w_i>0,\quad \sum_{i=1}^{\mu} w_i=1,
    \label{eq:cmamean}
\end{equation}
where \(\bm{x}_{i:\lambda}^{(g+1)}\) denotes the \(i\)-th best
offspring.

The covariance matrix adapts using both the selected steps from
the current generation and an evolution path that accumulates
successive mean steps. 
CMA-ES variants have ranked among the best-performing methods on black-box optimization testbeds \citep{hansen2010bbob}, including on problems with highly multimodal
objectives. Examples include BIPOP-CMA-ES and HCMA on the
single-objective testbed
\citep{hansen2009bipop,loshchilov2013hcma}, and
HMO-CMA-ES on the biobjective testbed
\citep{loshchilov2016hmocma}.

\section{Residual Populations}

In a standard Transformer, the residual stream carries a
\(d_{\text{model}}\)-dimensional state for each token. Weight matrices
that read from or write to the residual stream have
\(d_{\text{model}}\) as an input or output dimension, respectively.
In nGPT, the corresponding weight vectors and the residual states
are normalized to unit norm. The final residual state is compared
with the output embedding vectors to predict the next token. 

In a standard pre-norm Transformer, the residual stream is updated as
\begin{equation}
    \vh_{\ell+1} \leftarrow \vh_\ell + \mathcal{F}_\ell(\vh_\ell),
\end{equation}
where \(\mathcal{F}_\ell\) denotes the attention or feed-forward
transformation, including its input normalization. For attention,
the dependence on other tokens is implicit. 

In architectures with wider residual streams, such as Qwen's
Gated Residual, the residual stream has width
\(\mu d_{\text{model}}\) per token, where \(\mu\) is the expansion
factor. Each block \(\mathcal{F}_\ell\) operates at width
\(d_{\text{model}}\). A read transformation \(\mathcal{R}_\ell\)
forms the block input from the widened residual state. A write
transformation \(\mathcal{W}_\ell\) uses the block output and the
current state to form the next residual state:
\begin{equation}
    \vh_{\ell+1}
    \leftarrow \mathcal{W}_\ell\!\left(
        \vh_\ell,\,
        \mathcal{F}_\ell\!\left(\mathcal{R}_\ell(\vh_\ell)\right)
    \right).
    \label{eq:writeread}
\end{equation}

In this work, we represent the \(\mu d_{\text{model}}\)-dimensional
residual state of each token as a population of \(\mu\) unit vectors
in \(\mathbb{R}^{d_{\text{model}}}\). Each state lies on the same unit
hypersphere as the \(d_{\text{model}}\)-dimensional normalized
parameter vectors in nGPT.

More generally, we allow each layer \(\ell\) to have its own
population size \(\mu_\ell\). This size can be specified in advance
or chosen dynamically based on the task or input sequence. 

\section{Evolution of Residual Populations}

Following the idea of Spherical Linear Interpolation (SLERP) by \citet{shoemake1985animating}, \cite{loshchilov2024ngpt} proposed (in the context of Transformers) to recombine any two points $\va$ and $\vb$ on the surface of the hypersphere along their geodesic. A relaxation to Linear Interpolation (LERP) 
\begin{align}
\text{LERP}(\va, \vb; \alpha) = (1 - \alpha)  \va + \alpha \vb \label{eq:lerp}
\end{align}
then could be rewritten in a more general form as 
\begin{align}
\va \leftarrow \va + \operatorname{diag}(\bm{\alpha})\,\mB(\vb-\va),
\end{align} 
where $\bm{\alpha} \in \mathbb{R}_{\geq 0}^{d_{\text{model}}}$ was denoted as \textbf{eigen }learning rates and $\mB\in \mathbb{R}^{d_{\text{model}} \times d_{\text{model}}}$ as a variable-metric matrix (see Appendix~\ref{app:highway} for the connection to Highway
Networks, \citealp{srivastava2015highway}). 
By setting $\mB$ to the identity matrix, $\va$ to $\vh_{\ell}$, $\vb$ to $\operatorname{Norm}\!\left(\mathcal{F}_\ell(\vh_\ell)\right)$ as a state transformed by a Transformer block $\mathcal{F}_\ell$ and normalized by \(\operatorname{Norm}(\vx)=\vx/\|\vx\|_2\) for a nonzero vector, the residual update of nGPT reads as 
\begin{align}
    \vh_{\ell+1}
    &\leftarrow
    \operatorname{Norm}\!\left(
        \vh_{\ell}
        +
        \bm{\alpha}_{\ell} \odot
        ( \operatorname{Norm}\!\left(\mathcal{F}_\ell(\vh_\ell)\right) -\vh_{\ell})
    \right)
    \label{eq:ATTNnew2}
\end{align}

This update defines the write transformation  \(\mathcal{W}_\ell\) of  \eqref{eq:writeread}, while the read transformation \(\mathcal{R}_\ell\) is the identity map. 

When the population size \(\mu_\ell\) is greater than 1, the read operation 
$\mathcal{R}:\mathbb{R}^{\mu_\ell d_{\text{model}}}\to
\mathbb{R}^{d_{\text{model}}}$ should map the \(\mu_\ell d_{\text{model}}\)-dimensional residual state (in our case, a population of \(\mu_\ell\) unit-norm vectors) to the $d_{\text{model}}$-dimensional state that the transformation block $\mathcal{F}_\ell$ (attention, MoE, etc.) typically operates on. The most general linear read applies a matrix
\(\bm{W}_{\text{read}}\in
\mathbb{R}^{d_{\text{model}}\times(\mu d_{\text{model}})}\)
to the concatenated streams. Its \(k\)-th column block
\(\bm{W}_{\text{read}}^{(k)}\) has size
\(d_{\text{model}}\times d_{\text{model}}\) and acts on stream \(k\). In our implementation, we
use diagonal blocks
$\bm{W}_{\text{read}}^{(k)}=\operatorname{diag}(\vw^{(k)})$,
where $\vw^{(k)}\in\mathbb{R}^{d_{\text{model}}}$. This gives a
separate weighted sum across the \(\mu_\ell\) streams for each feature.
We normalize the read before passing it to $\mathcal{F}$, and
normalize the block output to obtain a proposal shared by all streams:
\begin{align}
    \vh_{\ell,\text{read}}
    &=
    \operatorname{Norm}\!\left(
        \mathcal{R}(\vh^{(1)}_{\ell},\ldots,\vh^{(\mu_\ell)}_{\ell})
    \right)
    =
    \operatorname{Norm}\!\left(
        \sum_{k=1}^{\mu_\ell} \vw^{(k)}_{\ell} \odot \vh^{(k)}_{\ell}
    \right),
    \label{eq:multi_sphere_read}
    \\
    \vh_{\ell,\mathcal{F}}
    &=
    \operatorname{Norm}\!\left(\mathcal{F}(\vh_{\ell,\text{read}})\right).
    \label{eq:multi_sphere_proposal}
\end{align}
We then apply the nGPT update to each stream using its own vector of
eigen learning rates
$\bm{\alpha}_{\ell}^{(k)}\in\mathbb{R}_{\geq 0}^{d_{\text{model}}}$:
\begin{equation}
    \vh^{(k)}_{\ell+1}
    \leftarrow
    \operatorname{Norm}\!\left(
        \vh^{(k)}_{\ell}
        + \bm{\alpha}_{\ell}^{(k)} \odot
        \bigl(\vh_{\ell,\mathcal{F}}-\vh^{(k)}_{\ell}\bigr)
    \right),
    \qquad k=1,\ldots,\mu_\ell.
    \label{eq:multi_sphere_update}
\end{equation}
The read weights $\vw_{\ell}^{(k)}$ and the eigen learning rates
$\bm{\alpha}_{\ell}^{(k)}$ are learned separately for each block and are
shared across tokens. In the spherical read parameterization, we
constrain the \(\mu_\ell\) read coefficients for each feature $j$ to satisfy
$\sum_{k=1}^{\mu_\ell}(w_{\ell,j}^{(k)})^2=1$. We initialize the streams with copies of the same normalized token
embedding. The initial effective eigen learning rates range from
\(0.05\) to \(0.15\) across streams, allowing the states to follow
different trajectories from the first update. A final learned read
combines the streams and normalizes the result before the output
projection.

In single-objective Evolution Strategies, the parent population is typically not stored but aggregated by the mean of the distribution $\bm{m}^{(g)}$ as in \eqref{eq:cmamean}. Our read transformation of \eqref{eq:multi_sphere_read} therefore can be viewed as a recombination of the parent population states into a single solution to be transformed by $\mathcal{F}$.

\section{Impact of population size}
\label{sec:popsize}

We study population sizes \(\mu=1,2,3,4\) on the 1B, 2B, 4B, and 7B
rungs of the hybrid Mamba-2--Transformer nGPT MoE ladder, with
\(\mu_\ell=\mu\) across layers in each run. Appendix~\ref{app:setup}
describes the model ladder and the experimental setup.

\begin{figure}[!t]
    \centering
    \includegraphics[width=0.9\linewidth]{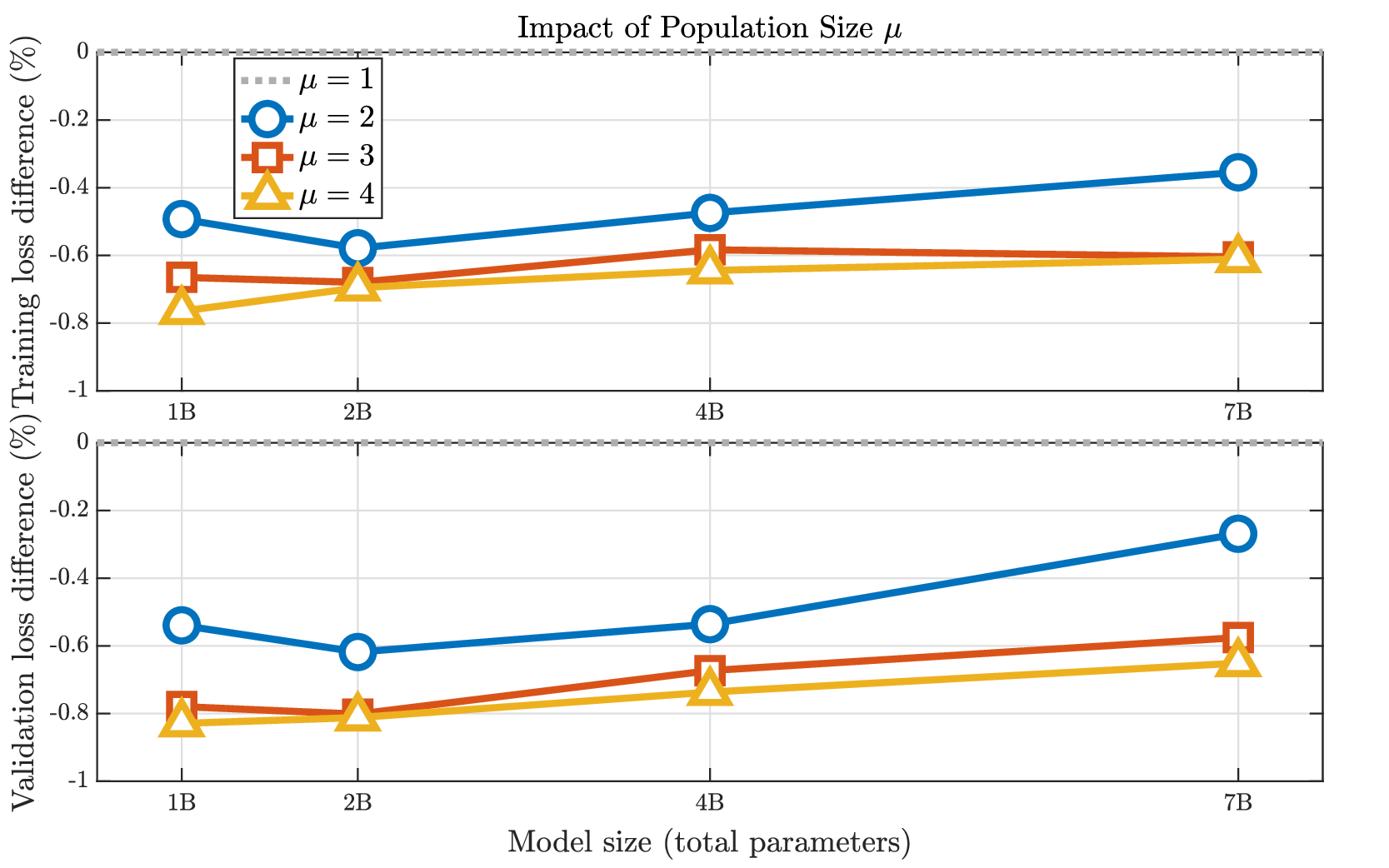}
    \caption{Training loss differences (top) and validation loss
    differences (bottom) for nGPT MoE models with population sizes
    \(\mu=2,3,4\). The horizontal axis shows total parameter count.
    The vertical axis shows the loss difference from the \(\mu=1\)
    baseline, expressed as a percentage of that baseline loss for
    the same model size and data split.}
    \label{fig:ksphere}
\end{figure}

Figure~\ref{fig:ksphere} shows the change in training and validation
loss relative to the single-stream model at each size. Using multiple residual streams reduces both training and validation 
loss relative to \(\mu_\ell=1\), with the reductions generally growing
with \(\mu_\ell\).

\begin{figure}[!t]
    \centering
    \includegraphics[width=\linewidth]{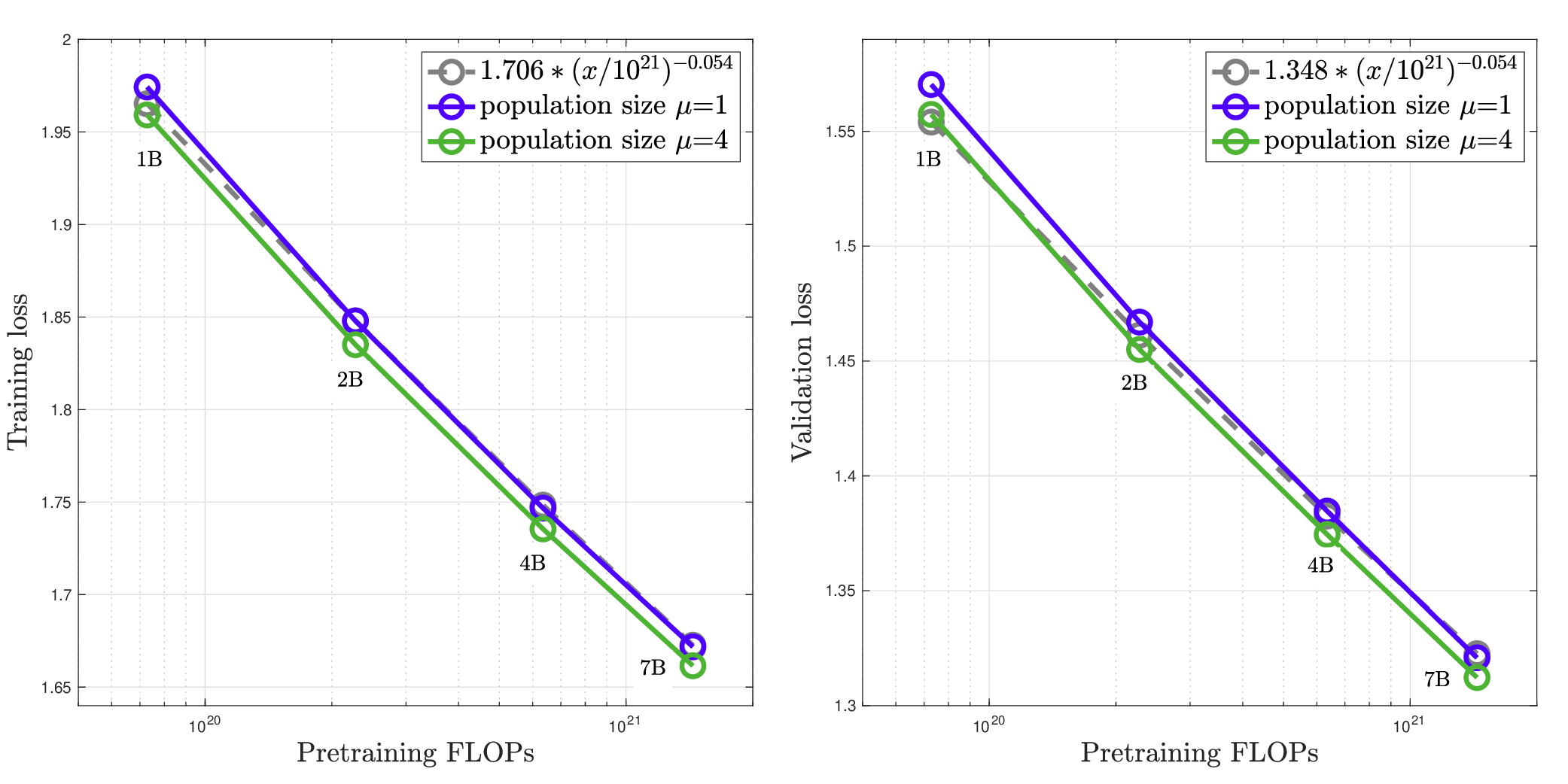}
    \caption{Scaling of nGPT MoE models with population size $\mu=1$ and  $\mu=4$. Training results (left) and
    validation results (right) versus pretraining FLOPs \(C\).  The gray dashed curves in the top row show
    \(L_{\mathrm{ref}}=a(C/10^{21})^{-0.054}\), with \(a=1.706\).}
    \label{fig:mulosscale}
\end{figure}

Under the reference scaling law \(L(C)\propto C^{-0.054}\) observed by \cite{loshchilov2026trainingngpt} (see also Figure~\ref{fig:mulosscale}),
obtaining a \(0.75\%\) reduction in loss along the single-stream
scaling curve would require about \(15\%\) more pretraining FLOPs. Given the implied compute savings and assuming that the relative overhead decreases with model size, a certain population size $\mu_\ell>1$ is likely to lead to net gains in most scenarios.

\begin{figure}[!t]
    \centering
    \includegraphics[width=\linewidth]{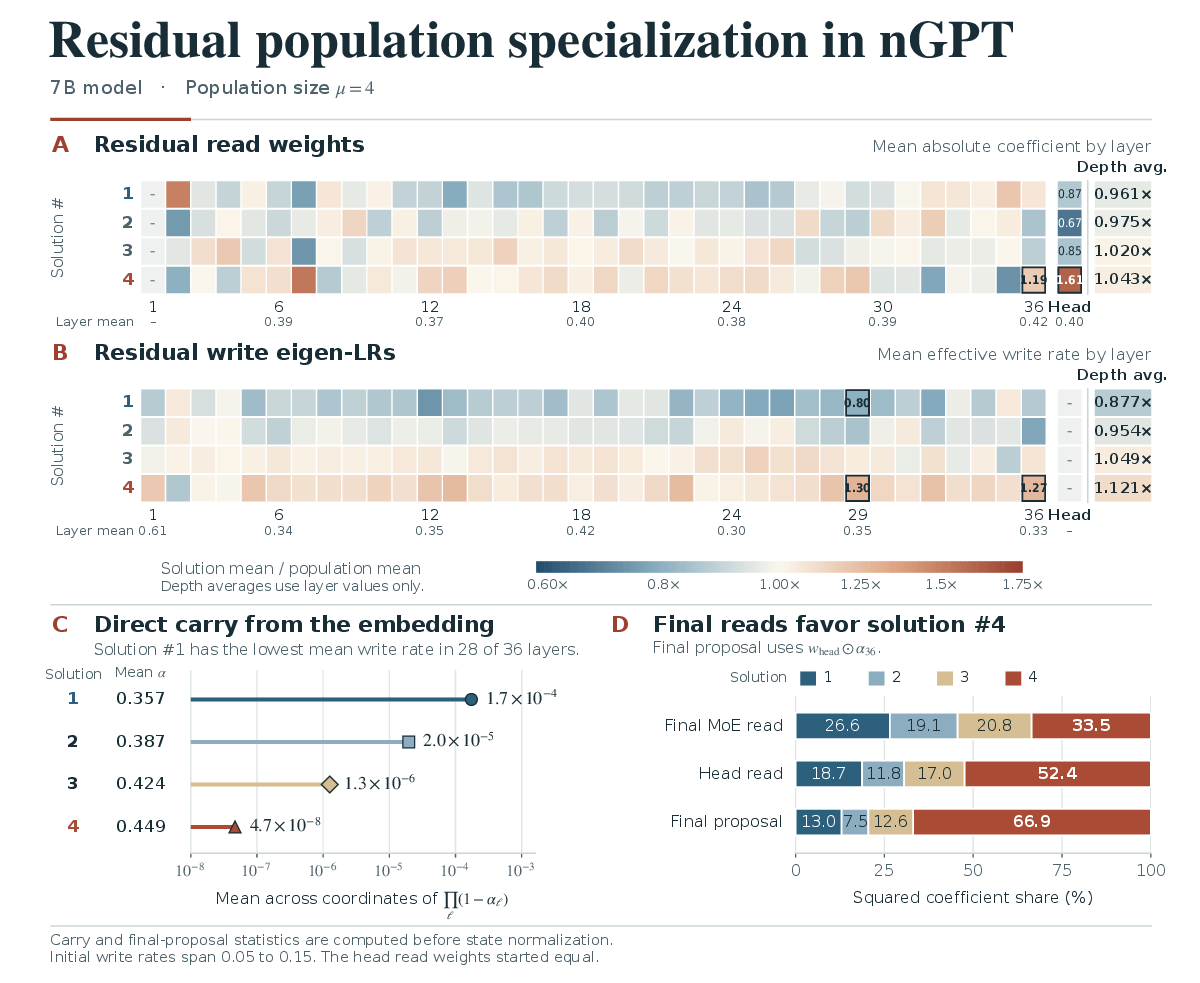}
\caption{\textbf{Residual population specialization in 7B nGPT.}
We analyze the checkpoint at the end of training with population size
$\mu=4$. \textbf{(A)} Mean absolute read coefficients and
\textbf{(B)} mean effective write eigen-LRs for each solution.
Each column is divided by its mean across the four solutions, shown
below the heatmap in original units. The rightmost column averages
these ratios across layers with a learned read in~(A) and across all
write layers in~(B). The vocabulary head is shown separately.
\textbf{(C)} Mean across hidden coordinates of the direct carry
coefficient $\prod_{\ell=1}^{36}(1-\alpha_{\ell,s,j})$ for solution
$s$ and coordinate $j$. \textbf{(D)} Per-solution shares of the total
squared coefficients for the read into the final MoE, the vocabulary
head read, and the final proposal weighted by the head read,
$\bm{w}_{\mathrm{head},s}\odot\bm{\alpha}_{36,s}$.
The carry and final-proposal coefficients are computed before state
normalization.}
\label{fig:residual_population_7b}
\end{figure}

Figure~\ref{fig:residual_population_7b} shows that by the end of training of the 7B model with \(\mu_\ell=4\), the four solutions
develop distinct write rates. The depth-averaged read strengths range
from $0.961$ to $1.043$ times the population mean, and the corresponding
write rates range from $0.877$ to $1.121$ times the mean. Solution~1 has
the lowest mean eigen-LR in 28 of 36 layers. All four solutions start
from the same token embedding, and each write scales the previous
state by $1-\alpha_{\ell,s,j}$ before normalization. The resulting
direct carry coefficient is largest for solution~1
($1.7\times10^{-4}$ on average, compared with $4.7\times10^{-8}$ for
solution~4). This is consistent with solution~1 preserving more of
the input representation through the direct residual path. The
initialization encourages this ordering by assigning write rates of
$0.05$ to solution~1 and $0.15$ to solution~4.

Solution~4 receives a larger share of the read coefficients near the
output. Its share of the squared coefficients is $33.5\%$ at the input
to the final MoE and $52.4\%$ at the vocabulary head. Multiplying the
head coefficients by the eigen-LRs of the final write raises its share
to $66.9\%$ for the final proposal. The head read starts with equal
coefficients across solutions, so its preference for solution~4 develops
during training. Together, these measurements suggest that solution~1
provides a slower-changing path through the residual population, while
solution~4 provides the most strongly weighted path from the final block
proposal to the head. The contribution of each path on a given token
also depends on the residual states and their normalization.

%\section{Alternative options}
%\subsection{Solution-specific parameterization of MoE}
\section{Solution-specific parameterizations}
\subsection{MoE experts generate $\lambda$ solutions}

\begin{figure}[!t]
    \centering
    \includegraphics[width=0.9\linewidth]{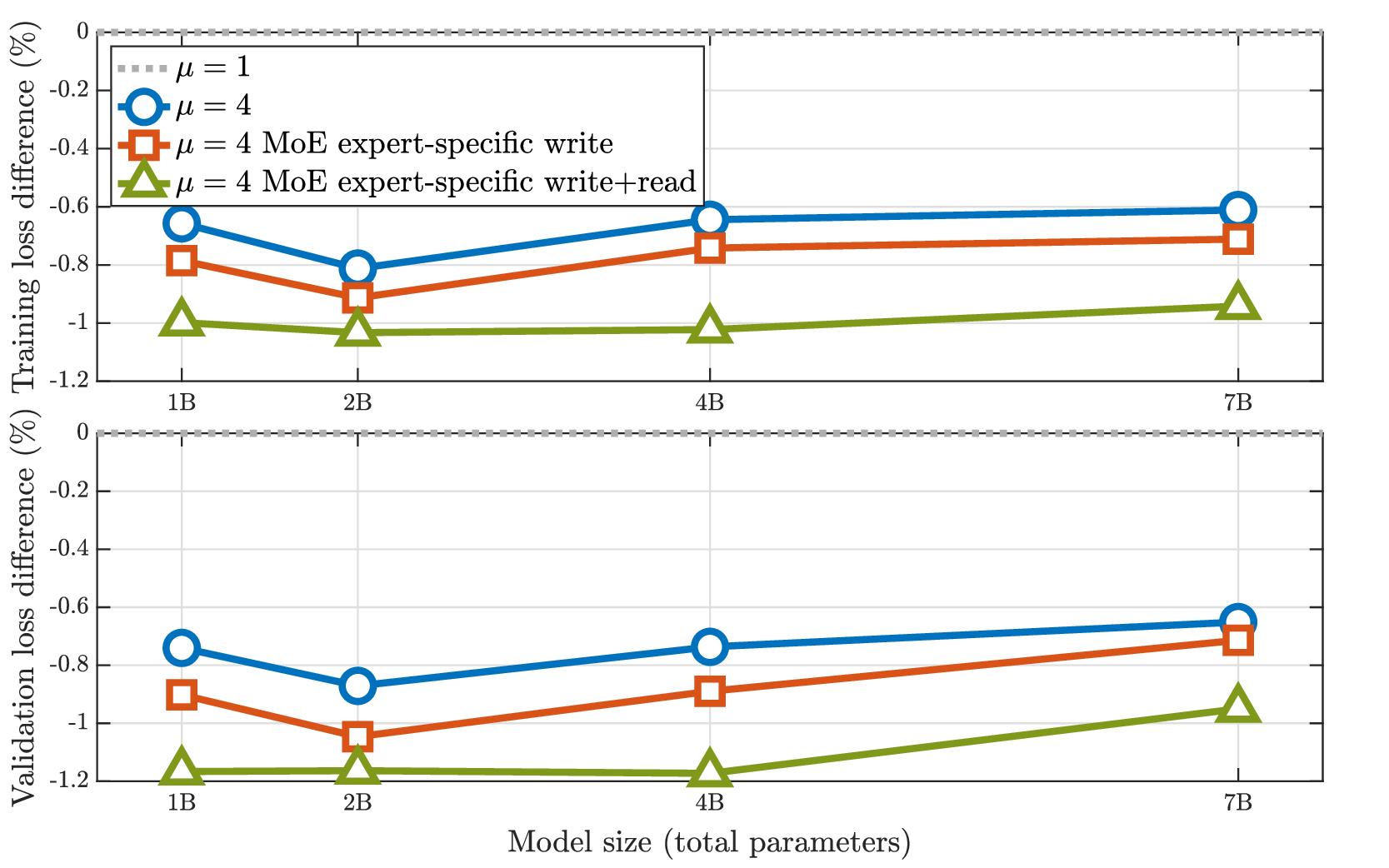}
    \caption{Training loss differences (top) and validation loss
    differences (bottom) for the default and MoE-specific implementations of the nGPT MoE models with \(\mu=4\). The horizontal axis shows total parameter count.
    The vertical axis shows the loss difference from the \(\mu=1\)
    baseline, expressed as a percentage of that baseline loss for
    the same model size and data split.}
    \label{fig:ksphere_variants}
\end{figure}

The MoE block contains most of the parameters in our models. We explored
whether the same set of experts could propose a different update direction
for each solution out of $\mu$ solutions of the residual population. 
This leads to $\lambda=\mu$ solutions generated by each MoE block. 

For a given token, let $\mathcal{E}$ denote the set of selected experts,
$p_e$ the routing weight of expert $e$, and
$\bm{z}_e \in \mathbb{R}^{d_{\text{model}}}$ its output. The router and the
experts operate on a common read of the population. Each expert is
evaluated once, including its usual internal activation scaling
(e.g., $\vs_{uv}$ for SwiGLU). When a shared expert is present, we include
it in $\mathcal{E}$ with $p_e=1$ and absorb any shared-expert gate into
$\bm{z}_e$.

We associate expert $e$ with a feature-wise gain vector
$\bm{g}_e^{(k)} \in \mathbb{R}^{d_{\text{model}}}$ for each solution $k$.
We fix $\bm{g}_e^{(1)}=\bm{1}$, so the first solution receives the usual
MoE output. The gains for the remaining $\mu-1$ solutions are trainable
and initialized to one. We apply these gains before aggregating the
experts and normalize the resulting sum for each solution:
\begin{align}
    \vh_{{\ell},\text{M}}^{(k)}
    &=
    \operatorname{Norm}\!\left(
        \sum_{e \in \mathcal{E}} p_e\,
        \bigl(\bm{g}_e^{(k)} \odot \bm{z}_e\bigr)
    \right),
    \qquad k=1,\ldots,\mu .
\end{align}
The same routed experts and routing weights can therefore produce
different directions by contributing different features to each solution.
Each normalized proposal updates its corresponding residual solution
using its own vector of eigen learning rates:
\begin{align}
    \vh^{(k)}_{\ell+1}
    &\leftarrow
    \operatorname{Norm}\!\left(
        \vh^{(k)}_{\ell}
        +
        \bm{\alpha}_{{\ell},\text{M}}^{(k)}
        \odot
        \bigl(\vh_{{\ell},\text{M}}^{(k)}-\vh^{(k)}_{\ell}\bigr)
    \right).
\end{align}
This parameterization adds $(\mu-1)d_{\text{model}}$ trainable gains per
expert and reuses each expert's output across all $\mu$ proposals. The approach can be interpreted as MoE experts generating \(\lambda=4\) solutions to update \(\mu=4\) solutions of the population. 

In Figure~\ref{fig:ksphere_variants}, our MoE expert-specific write  variant improves the baseline with \(\mu=4\). 

\begin{figure}[!t]
    \centering
    \includegraphics[width=\linewidth]{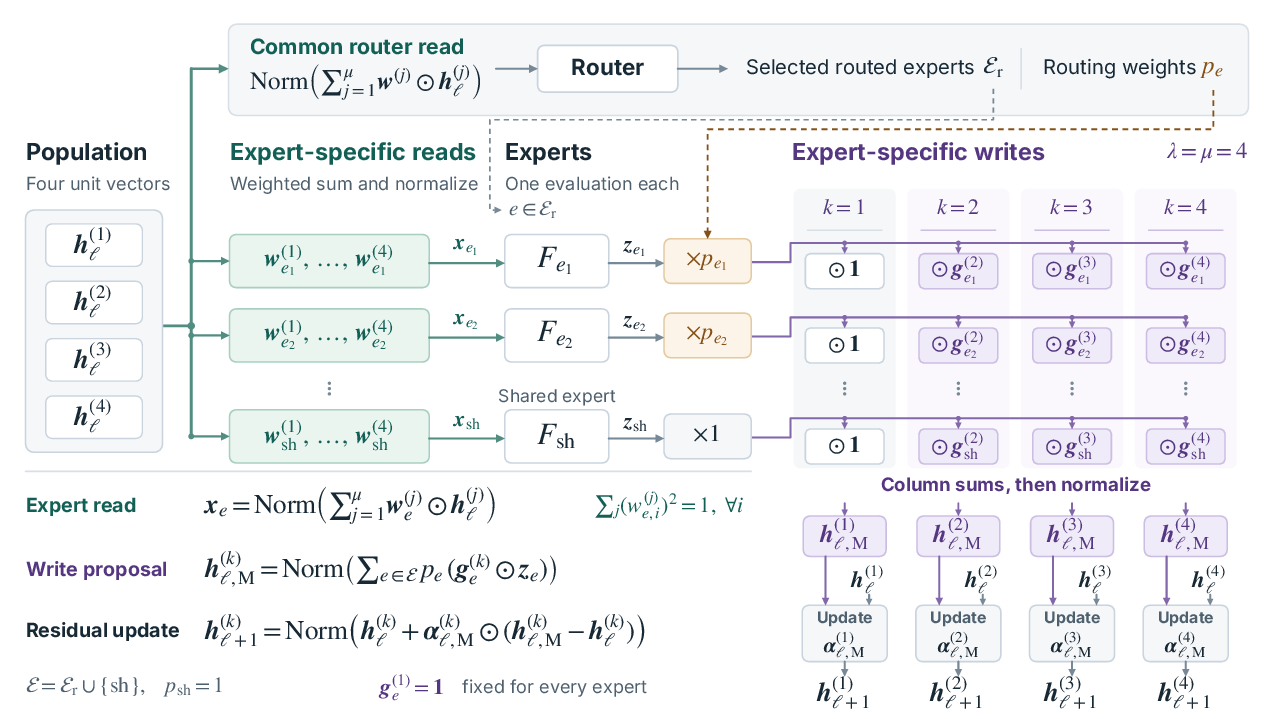}
    \caption{\textbf{Expert-specific reads and writes in nGPT MoE
    ($\mu=\lambda=4$).}
    The router uses a common population read to select routed experts
    and assign routing weights $p_e$. Each active expert is evaluated
    once on its own normalized mixture of the residual states.
    The same expert outputs are reused across the four proposals.
    For solution $k$, feature-wise gains $\bm{g}_e^{(k)}$ modulate the
    expert outputs before their routing-weighted sum is normalized.
    We fix $\bm{g}_e^{(1)}=\bm{1}$ for every expert.
    Each proposal updates its corresponding residual state using
    the eigen learning rates $\bm{\alpha}_{\ell,\mathrm{M}}^{(k)}$.
    Two routed experts are shown alongside the shared expert
    ($p_{\mathrm{sh}}=1$).}
    \label{fig:moe_expert_reads_writes}
\end{figure}

\subsection{MoE experts differently read from the population}

Our baseline approach described by \eqref{eq:multi_sphere_proposal} 
aggregated $\mu$ solutions into a single solution to be used in each block. For the case of MoE, we found a way to enrich this by letting each expert have its own read/view of the population. 

The router uses the common read $h_{\ell,\mathrm{read}}$ to select the
routed experts and assign their routing weights $p_{\ell,e}$. Once an
expert $e$ is selected, it receives its own normalized mixture of the
residual solutions:
\begin{equation}
    x_{\ell,e}
    = \operatorname{Norm}\!\left(
        \sum_{k=1}^{\mu} w_{\ell,e}^{(k)} \odot h_\ell^{(k)}
      \right),
    \qquad
    z_{\ell,e} = F_{\ell,e}(x_{\ell,e}),
    \label{eq:moe_expert_population_read}
\end{equation}
where $w_{\ell,e}^{(k)} \in \mathbb{R}^{d_{\mathrm{model}}}$ is the
feature-wise read weight for solution $k$. The shared expert also has
its own read. As with the common spherical read, we constrain the
coefficients across solutions to have unit norm for each feature:
\begin{equation}
    \sum_{k=1}^{\mu} \bigl(w_{\ell,e,i}^{(k)}\bigr)^2 = 1,
    \qquad i=1,\ldots,d_{\mathrm{model}}.
\end{equation}
We initialize all coefficients to $1/\sqrt{\mu}$, so every expert starts
with the same mixture and can learn a different read during training.

These reads can be combined with the solution-specific output gains desribed in the previous section (see Figure \ref{fig:moe_expert_reads_writes}). Thus, the read weights determine
which parts of the population an expert sees, and the output gains
determine how its result contributes to each solution's proposal.

This adds $\mu d_{\mathrm{model}}$ read coefficients per expert in each
MoE layer, leading to about 0.1\% increase active parameters count. We form the reads before expert-parallel dispatch, sending
one $d_{\mathrm{model}}$-dimensional vector per token-expert assignment.
Each expert is evaluated once per assigned token, and its output is
reused across the $\mu$ proposals.

Figure~\ref{fig:ksphere_variants} shows that the proposed expert-specific read allows to improve the results of the expert-specific write. 

Qwen4-35B-A3B's Gated Residual architecture also maintains four
residual streams and reuses expert outputs across them
\citep{qwen2026design,qwen4-35ba3b}. It uses token-dependent,
feature-wise gates to form a common input for the router and experts,
then adds the same aggregated MoE output to each stream with a
token-dependent scalar gate. In our expert-specific variant, the
router uses a common read and each selected expert receives its own
normalized mixture of the residual states. On the write side, our
feature-wise gains act on individual expert outputs before aggregation,
so the same expert evaluations can produce a different proposal
direction for each solution. We normalize each residual state after
applying its eigen learning rates.

\section{Simple loops}

\begin{figure}[!t]
    \centering
    \includegraphics[width=0.9\linewidth]{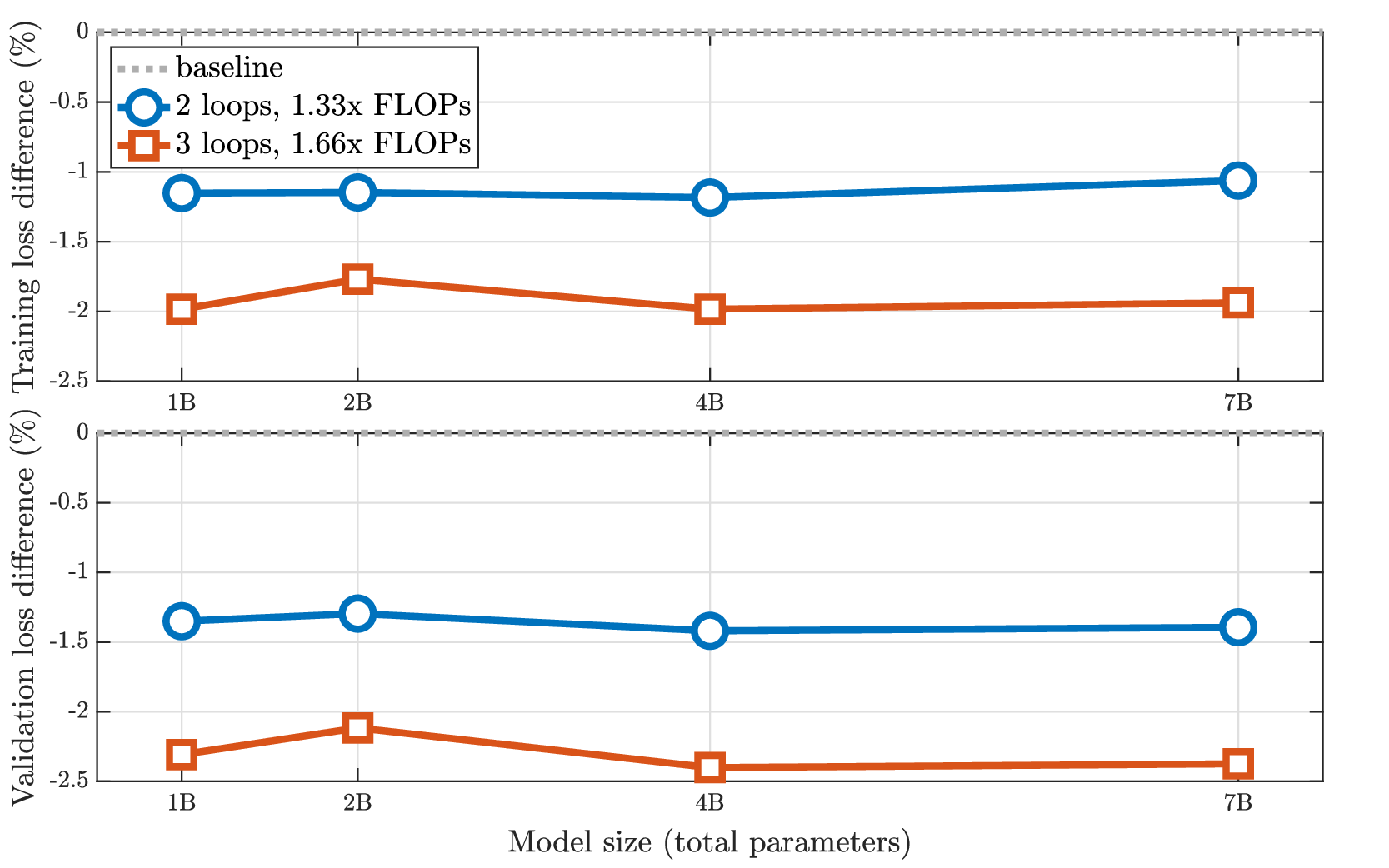}
    \caption{Differences in training loss (top) and validation loss
(bottom) for nGPT MoE models with two or three total passes through
the looped block, plotted against total parameter count.
For each model size and data split, differences are expressed as
percentages of the loss of the \(\mu=4\) baseline without loops.}
    \label{fig:loops1}
\end{figure}

\begin{figure}[!t]
    \centering
    \includegraphics[width=\linewidth]{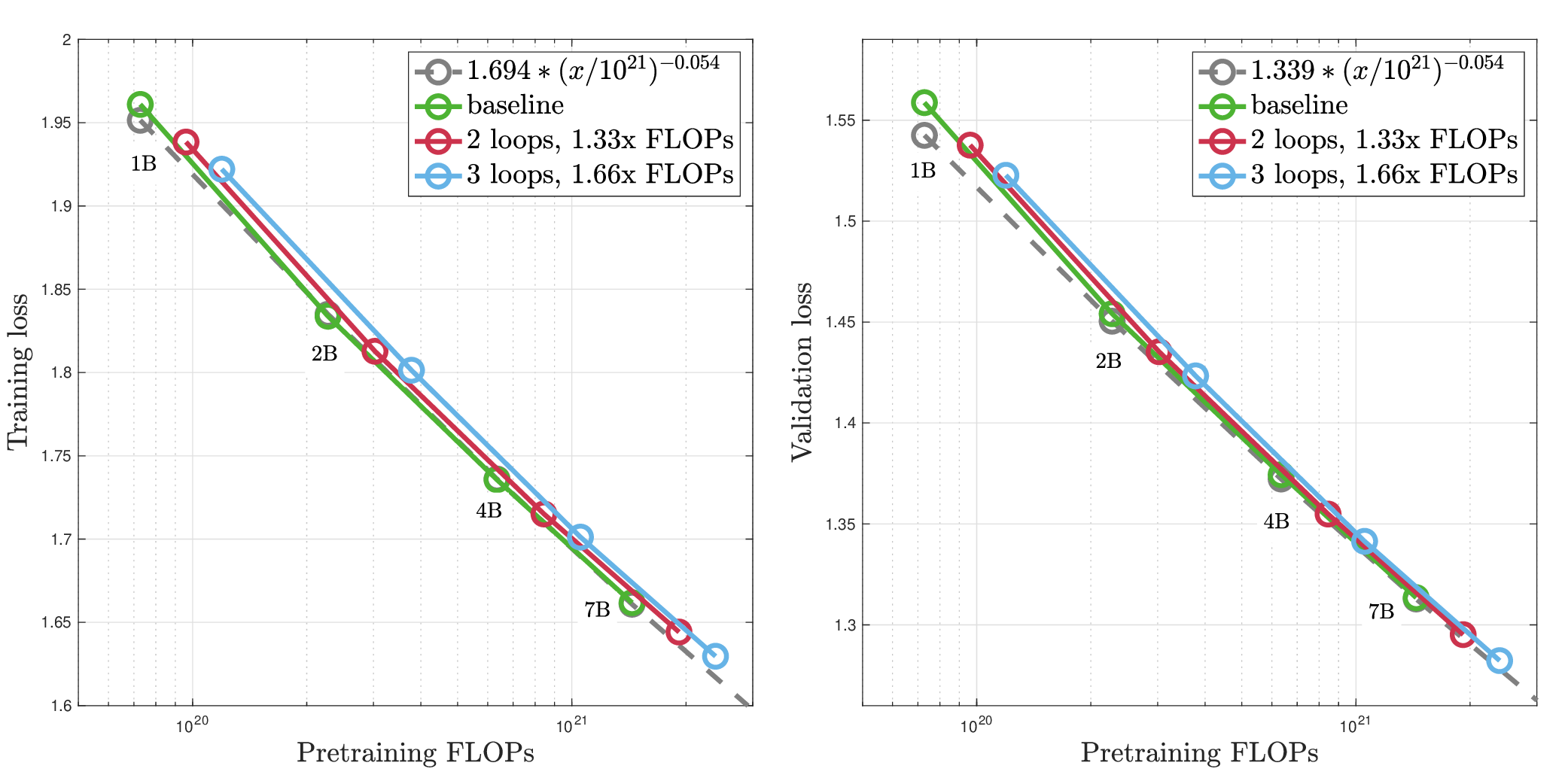}
    \caption{Scaling of nGPT MoE models with and without layer loops.
    Training loss (left) and validation loss (right) are plotted
    against pretraining FLOPs \(C\). The baseline is an nGPT MoE model with $\mu=4$ and no solution-specific reads or writes. The looped models make two or three total passes through a block spanning roughly one third of
    the layers. Excluding embeddings, this adds approximately
    \(33\%\) and \(66\%\) to the FLOPs of the baseline model,
    respectively. }
    \label{fig:loops2}
\end{figure}

An early example of recurrence at multiple time scales is history
compression \citep{schmidhuber1992learning}.
Later, \citet{pinheiro2014recurrent} repeatedly applied a shared
convolutional network to refine scene labels, and \citet{liao2016bridging}
showed that a residual network with shared weights can be viewed as
an unrolled recurrent network. The Universal Transformer applied
depth recurrence to self-attention, refining token representations
over several passes through a shared block \citep{dehghani2019universal}.

MoEUT combined recurrence in depth with sparse experts
\citep{csordas2024moeut}, and \citet{geiping2025scaling} used a recurrent
block to vary the amount of computation at inference. More recently,
LoopMoE and SMELT studied the effect of repeating a middle block
during MoE pretraining while controlling for parameter count and
FLOPs per token \citep{chen2026loopmoe,wang2026smelt}. For algorithmic
puzzles, \citet{zela2026spherical} formulated nGPT loops as damped
fixed-point iterations on the unit hypersphere. \citet{fishman2026dory}
presented Dory1.0-4B, a dense nGPT model that repeats a shared middle
block.

Here we test two and three total passes through a block of intermediate layers spanning roughly one third of the stack in hybrid nGPT MoE models. We compare
training and validation losses with those of the corresponding
\(\mu=4\) baselines without loops, both at the same model size and as
a function of pretraining FLOPs.

Figure~\ref{fig:loops1} shows that, in line with prior work, both
loop configurations reduce final loss at the same model size.
The relative reduction in validation loss is about 0.4-0.5\% 
 larger than the reduction in training loss,
raising the question of whether parameter sharing has a regularizing effect. Excluding embeddings, each additional pass
adds about \(33\%\) of the baseline model's training FLOPs. Looping
also increases inference cost. Targeted techniques can reduce both
costs. Here we report results for simple loops without further
optimization.

Figure~\ref{fig:loops2} shows that both loop configurations require
more training FLOPs to reach the same loss as the baseline. The gap
appears to narrow at larger model sizes and higher compute budgets,
making two passes a reasonable alternative at larger scales.
\citet{chen2026modelgrowth} suggest that the compute-optimal loop
count increases with the training FLOP budget in a data-constrained
setting where the same corpus is used for multiple epochs.

\FloatBarrier
\section{Conclusion}

We propose to view the wider residual stream as a population of
solutions. In the case of nGPT, it is natural to view these solutions
as points on the hypersphere by normalizing each to unit norm.
We link this view to Evolution Strategies and their approaches to
recombination and sampling. The initial experiments confirm the
known advantages of wider residual streams. We propose a way to vary the solutions generated by Transformer blocks with little additional computation.  We also examine the trade-off between loss and pretraining compute for simple loops over intermediate layers.

\textbf{Limitations}: This work provides only a high-level discussion of the overheads of the proposed modifications.

\bibliography{iclr2025_conference}
\bibliographystyle{iclr2025_conference}

\clearpage
\appendix

\section{Highway Gates and Eigen Learning Rates}
\label{app:highway}

Using our notation, the coupled update of Highway Networks
\citep{srivastava2015highway} reads
\begin{equation}
    \vh_{\ell+1}
    =
    \vh_\ell
    + \vg_\ell(\vh_\ell)\odot
      \bigl(\mathcal{F}_\ell(\vh_\ell)-\vh_\ell\bigr),
\end{equation}
where \(\vg_\ell(\vh_\ell)\) is the input-dependent transform gate
and \(\mathbf{1}-\vg_\ell(\vh_\ell)\) is the carry gate. In the same
form, the nGPT update in \eqref{eq:ATTNnew2} reads
\begin{equation}
    \vh_{\ell+1}
    =
    \operatorname{Norm}\!\left(
        \vh_\ell
        + \bm{\alpha}_\ell\odot
          \bigl(\operatorname{Norm}(\mathcal{F}_\ell(\vh_\ell))
                -\vh_\ell\bigr)
    \right).
\end{equation}
The inner normalization makes the block output a unit-norm
proposal. The outer normalization retracts the updated state to
the unit hypersphere.

Let \(\vu_\ell=\mathcal{F}_\ell(\vh_\ell)\) and
\(D_\ell=\operatorname{diag}(\bm{\alpha}_\ell)\). Absorbing
\(D_\ell\) into the output projection would move it inside the
inner normalization. The two placements give
\begin{equation}
    D_\ell\operatorname{Norm}(\vu_\ell)
    = \frac{D_\ell\vu_\ell}{\|\vu_\ell\|_2},
    \qquad
    \operatorname{Norm}(D_\ell\vu_\ell)
    = \frac{D_\ell\vu_\ell}{\|D_\ell\vu_\ell\|_2},
\end{equation}
when both denominators are nonzero. The different denominators
generally change the scale of the transformed term relative to the
carry term \((I-D_\ell)\vh_\ell\). This can change the direction of
the recombined state, which is what the outer normalization
preserves. The scalar case \(D_\ell=cI\), \(c>0\), illustrates the
point. The inner normalization cancels a gain \(c\) applied in the
output projection. Applied after that normalization, \(c\) scales
the displacement \(\operatorname{Norm}(\vu_\ell)-\vh_\ell\).

Thus \(D_\ell\) is an explicit step-size operator on the displacement
between two unit-norm states. Its eigenvalues
\(\alpha_{\ell,i}\) give the step sizes along the coordinate axes
before retraction. In this sense, they are eigen learning rates
\citep{loshchilov2024ngpt}.

\FloatBarrier

\section{Experimental Setup}
\label{app:setup}

\subsection{Model family and data}

The setup is as proposed by \citet{loshchilov2026trainingngpt}.
We use the Nemotron-3 Nano scaling ladder and the pretraining data
developed by the Nemotron Team
\citep{blakeman2025nemotron,dao2024mamba2,name2026personal}.
We experiment the 1B, 2B, 4B, and 7B rungs of
this hybrid Mamba-2--Transformer nGPT MoE family. The model labels
refer to approximate total parameter counts. We use sequences of
8192 tokens, TikTokenizer, and untied input and output
embeddings. The routed and shared experts use SwiGLU
\citep{shazeer2020glu}.
Each MoE block has 128 routed
experts and a shared expert. Each token activates six routed experts.
The sigmoid router uses FP32 scores, a top-\(k\) scaling factor of
\(2.5\), an expert bias update rate of \(3\times10^{-3}\), and a
sequence-level auxiliary load-balancing loss. Its coefficient warms
up linearly from \(1\%\) of the value in the table over the first
\(5\%\) of training. Attention uses two query groups and 128 channels
per head. The launch configurations use FlashAttention, zero hidden
and attention dropout, BF16, and a distributed optimizer with
tensor, pipeline, and expert parallel sizes of \(1\), \(1\), and \(8\),
respectively.

\subsection{Token budgets and batch sizes}

Table~\ref{tab:ngpt_angular_ladder} gives the model sizes, token
budgets, and the reference batch size ladder. We count a global
batch in sequences per optimizer step. Multiplying by 8192 gives
the batch size in tokens per optimizer step. The ladder ratio is
\begin{equation}
    q_{\mathrm{ladder}}
    = \frac{D}{N_{\mathrm{act}}+N_{\mathrm{in\,emb}}},
    \label{eq:reference_ladder_tpp}
\end{equation}
where \(D\) is the token budget, \(N_{\mathrm{act}}\) is the active
parameter count excluding the input embedding matrix, and
\(N_{\mathrm{in\,emb}}\) counts all parameters in that matrix.
The active count includes the output projection and the active
experts. The token budgets for the population rungs are 88B, 140B,
215B, and 310B.

\begin{table}[t]
\centering
\setlength{\tabcolsep}{3pt}
\caption{
The residual population comparisons use the 1B, 2B, 4B, and 7B
model rungs. 
Parameter counts are estimates. Active counts include the output
projection, the shared experts, and six routed experts per MoE layer.
The ratio \(q_{\mathrm{ladder}}\) is the configured training token
budget divided by the count in the ``Active + input emb.'' column,
which includes all parameters in the input embedding matrix.
Each sequence contains 8192 tokens.}
\label{tab:ngpt_angular_ladder}
\begin{tabular}{@{}l*{9}{r}@{}}
\toprule
& & \multicolumn{3}{c}{Parameters (B)} &
& \multicolumn{2}{c}{Global batch} & & \\
\cmidrule(lr){3-5}
\cmidrule(lr){7-8}
\shortstack{Model\\size} & \(d_{\text{model}}\)
& Total & Active & \shortstack{Active +\\{input emb.}}
& \shortstack{Training\\tokens (B)}
& Sequences & \shortstack{Tokens\\(M)} & \(q_{\mathrm{ladder}}\) & Steps \\
\midrule
1B  &  768 &  1.27 & 0.214 & 0.314 &   88 &  256 &  2.09 & 280 & 42057 \\
2B  & 1024 &  2.41 & 0.370 & 0.504 &  140 &  384 &  3.14 & 277 & 44504 \\
4B  & 1280 &  4.37 & 0.607 & 0.775 &  215 &  640 &  5.24 & 277 & 41008 \\
7B  & 1536 &  7.26 & 0.907 & 1.108 &  310 &  912 &  7.47 & 279 & 41493 \\
14B & 2048 & 14.72 & 1.740 & 2.008 &  560 & 1728 & 14.15 & 279 & 39560 \\
30B & 2688 & 31.45 & 3.224 & 3.577 & 1000 & 3072 & 25.16 & 279 & 39736 \\
\bottomrule
\end{tabular}
\end{table}

\FloatBarrier

\subsection{Mamba-2 and MoE blocks}

We use the normalized Mamba-2 and MoE blocks from 
\cite{loshchilov2026trainingngpt}. We normalize the parameter vectors
of the Mamba-2 input and output projections to unit norm. A learned
scalar \(s_{\mathrm{mamba}}\) sets the scale of the input activations
for SiLU, and a learned scalar \(s_{\mathrm{moe}}\) sets the input
scale of the sigmoid router.

\subsection{Logit Gradient Preconditioning (LGP)}

Let \(\vu\) denote the unscaled logits and \(\vs_z\) the learned
vocabulary-wise logit scales initialized to one. The forward pass
uses
\begin{equation}
    \vz = \vs_z\odot\vu.
    \label{eq:sz}
\end{equation}
The cross-entropy loss is computed from \(\vz\). We replace the
gradient entering the output projection by
\begin{equation}
    \frac{\partial\mathcal{L}}{\partial\vu}
    \leftarrow
    \frac{\vs_z}{\operatorname{mean}(\vs_z)}
    \odot\frac{\partial\mathcal{L}}{\partial\vz}.
\end{equation}

\subsection{GatedAdam}

The first and second moments follow the Adam recursions
\citep{kingma2014adam}, with \(\beta_1=\beta_2=0.975\) in the
reference recipe. Using the bias-corrected moments
\(\hat{\vm}_t,\hat{\vv}_t\), let
\begin{align}
    \vd_t &= \sqrt{\hat{\vv}_t}+\epsilon_{\mathrm{num}},\\
    \bm{\gamma}_t
    &= \sigma\!\left(a\log\frac{\vd_t}{\epsilon_{\mathrm{gate},t}}\right).
\end{align}
The reference GatedAdam proposal scales
\(\hat{\vm}_t/\vd_t\) by \(\bm{\gamma}_t\) coordinate-wise.
We use \(\epsilon_{\mathrm{num}}=10^{-14}\) and apply the angular
update of Appendix~\ref{app:angular} to the normalized vectors.
The reference recipe uses zero weight decay for these vectors.

The adaptive gate threshold is a geometric mean of the bias-corrected
second-moment scales from the previous step, computed separately
for each parameter tensor. For a tensor with $n$ coordinates, the threshold
at step $t$ is
\begin{equation}
    \epsilon_{\mathrm{gate},t}
    =
    \exp\!\left(
        \frac{1}{n}\sum_{i=1}^{n}
        \log\!\left(
            \max\!\left\{
                \sqrt{\hat v_{i,t-1}}, \epsilon_{\mathrm{num}}
            \right\}
        \right)
    \right).
    \label{eq:egatecalc}
\end{equation}
We use the fixed threshold $\epsilon_{\mathrm{gate}}=10^{-8}$
for the first update of each parameter tensor. We enable Nesterov
momentum and use the adaptive gate with \(a=0.10\). 
With Nesterov enabled, the numerator on the selected coordinates
is \((\beta_1\vm_t+(1-\beta_1)\vg_t)/(1-\beta_1^{t+1})\),
where \(\vg_t\) is the gradient used to update the moments and
\(\vm_t\) is the updated first moment. The optimizer computes
the candidate before applying the angular update.

The population launch configurations set the global gradient-norm
cap to \(1.0\). Second-moment growth clipping starts at step 500,
with growth limit \(100\) and floor \(10^{-10}\) on the
second-moment scale. The exploration noise configuration uses a
second-moment scale threshold of \(10^{-10}\) and a learning rate
multiplier of \(10\), with one application per step starting at
initialization, including the embeddings. 
Pre-moment tangent projection, second-moment growth clipping, and
post-moment exploration noise are described in
\citet{loshchilov2026trainingngpt}.

\subsection{Logarithmic learning rate decay}

Let \(T\) be the number of optimizer steps, and let \(t_w\) be
the end of warmup. For \(r=(t-t_w)/(T-t_w)\in[0,1]\), we use
\begin{equation}
    s(t) = s_{\mathrm{end}} +
    (s_{\mathrm{peak}}-s_{\mathrm{end}})
    \left[1-\frac{\log(1+r/\rho)}{\log(1+1/\rho)}\right].
\end{equation}
Warmup increases the scheduled value linearly to \(s_{\mathrm{peak}}\).
The same schedule form is used for target angles and scalar
learning rates, with the settings in
Tables~\ref{tab:ngpt_angular_schedule} and~\ref{tab:ngpt_scalar_schedule}.

\subsection{Angular parameter updates and schedules}
\label{app:angular}

In the original nGPT approach, updating and renormalizing a parameter
vector already produces an angular step on the hypersphere. 
Even at the same learning rate, the size of this step can vary
across vectors and over the course of training. 

\begin{figure}[!t]
    \centering
    \includegraphics[width=0.98\textwidth]{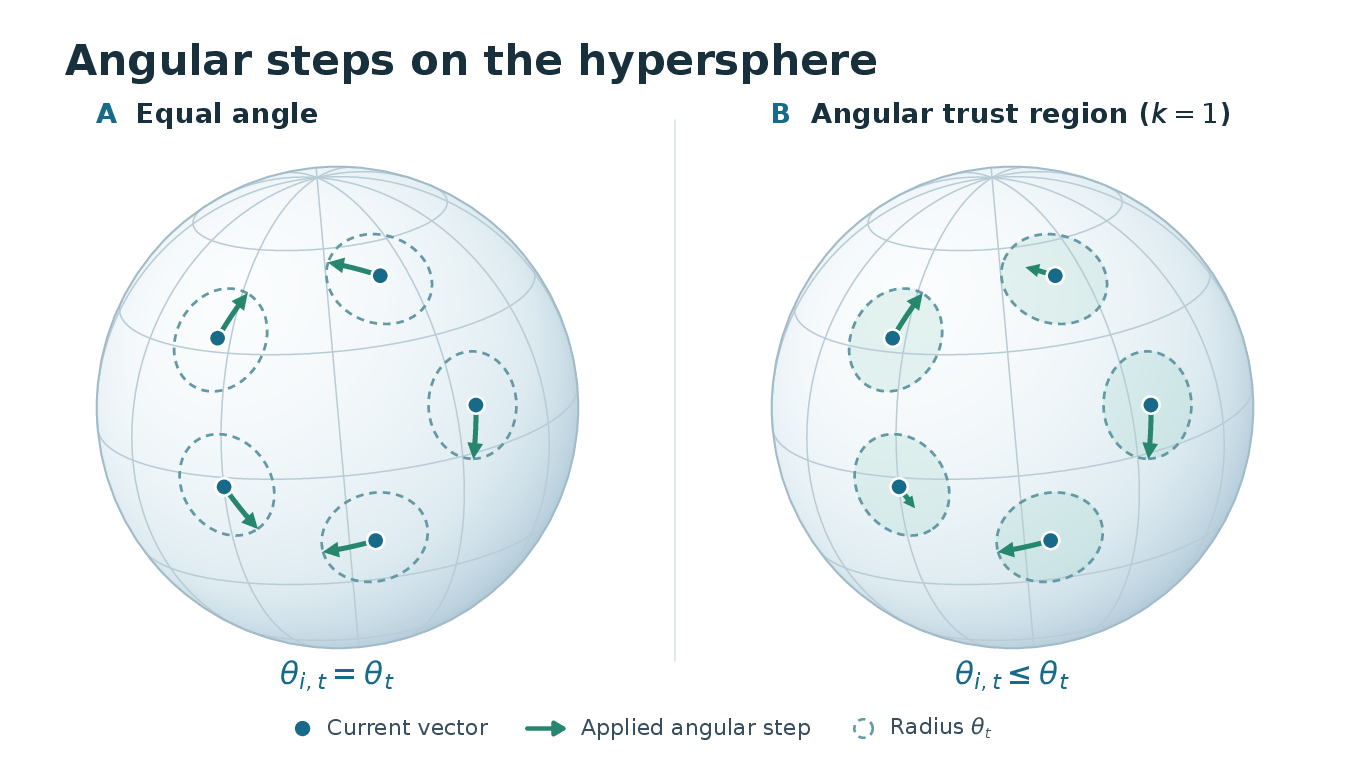}
    \caption{Angular updates on the unit hypersphere. The dots show
    the current normalized parameter vectors, the arrows show the applied steps,
    and the dashed circles mark angular distance $\theta_t$ from each
    current vector. \textbf{(A)} With \texttt{equal\_angle=1}, every
    nonzero tangent proposal gives a step of angle $\theta_t$.
    \textbf{(B)} With \texttt{equal\_angle=0} and $k=1$, proposals
    below the matrix mean give steps that end inside the trust region.
    Proposals at or above the mean reach its boundary.}
    \label{fig:angular_steps_comparison}
\end{figure}

Let $\vw_{i,t-1}$ be the $i$-th normalized parameter vector in
the matrix before step $t$, and let $\widetilde{\vw}_{i,t}$ be
its optimizer candidate before angular rescaling and clipping.
We denote the angle between these two vectors by $\phi_{i,t}$.
In both rules below, we use the tangent component of the optimizer
proposal as the direction of rotation. 
We schedule a target angle $\theta_t$ separately for each parameter
type and call it the \textit{angular learning rate} (ALR) at step $t$ \citep{loshchilov2026trainingngpt}. 

More explicitly, for a nonzero tangent component,
\begin{align}
    \vu_{i,t}
    &= \widetilde{\vw}_{i,t}
       - \langle\vw_{i,t-1},\widetilde{\vw}_{i,t}\rangle\vw_{i,t-1},\\
    \vw_{i,t}
    &= \cos(\theta_{i,t})\,\vw_{i,t-1}
       + \sin(\theta_{i,t})\,\frac{\vu_{i,t}}{\|\vu_{i,t}\|_2}.
\end{align}
A zero tangent component gives a zero angular step. The following
rules specify the applied angle \(\theta_{i,t}\).

\begin{itemize}
    \item With \texttt{equal\_angle=0}, we rescale the proposed angles
    of the $n$ normalized vectors in each matrix by a common factor
    so that their mean before clipping is $\theta_t$. We then cap
    each angle at $k\theta_t$. The applied angle is
    \begin{equation}
        \theta_{i,t}
        =
        \min\!\left\{
            \frac{\theta_t}{\bar{\phi}_t}\,\phi_{i,t},
            k\theta_t
        \right\},
        \qquad
        \bar{\phi}_t = \frac{1}{n}\sum_{j=1}^{n}\phi_{j,t}.
        \label{eq:thetanorm}
    \end{equation}
    If $\bar{\phi}_t=0$, the angular steps are zero. We use $k=1$,
    so proposed angles at or above the matrix mean give a step of
    $\theta_t$. 
    Smaller proposals give proportionally smaller steps.
    For a positive target, the mean applied angle is below $\theta_t$
    whenever the proposed angles differ. The cap $k\theta_t$ can be viewed as the radius of an angular trust region around the current vector $\vw_{i,t-1}$.

    \item With \texttt{equal\_angle=1}, we rotate each vector with a
    nonzero tangent proposal by $\theta_t$.
\end{itemize}

Figure~\ref{fig:angular_steps_comparison} illustrates the two rules
for applying the target angle $\theta_t$.

We use the first rule for most parameter types. For the SwiGLU
scaling parameters ($\vs_{uv}$), we concatenate the vectors across
experts and apply the first rule to the concatenated parameters.
We use the second rule for $\vs_{qk}$ and the Mamba normalization
parameters. These updates allow the scaling vectors to evolve on
their respective hyperspheres. To the best of our knowledge, this
treatment of the scaling parameters is novel.

\begin{figure}[!t]
    \centering
    \includegraphics[width=0.7\textwidth]{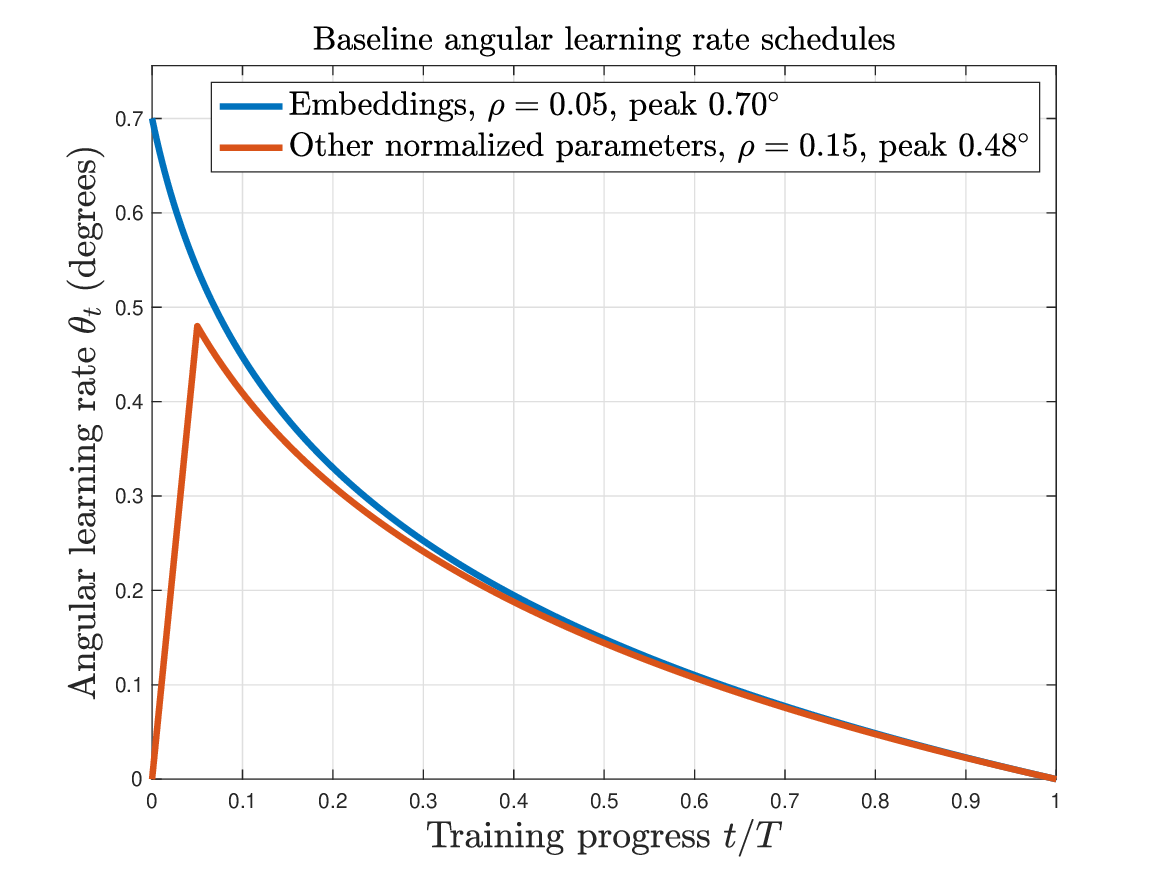}
    \caption{Example of angular learning rate schedules for embeddings
and most other normalized parameters. The schedules are based on
log-annealing with $\rho$ setting the shape of the decay.}
    \label{fig3:ALRs}
\end{figure}

The ALR settings for normalized parameters are given in
Table~\ref{tab:ngpt_angular_schedule}. For
non-normalized parameters, we use regular learning rate schedules
with the settings given in Table~\ref{tab:ngpt_scalar_schedule}.
Figure~\ref{fig3:ALRs} illustrates the ALR schedules for embeddings
and most other normalized parameters.

\begin{table}[t]
\centering
\small
\caption{Angular learning rate schedules. Warmup is given as a
percentage of training. \(\rho\) controls logarithmic decay.
The \texttt{depth\_read} schedule applies to the spherical read
coefficients when \(K>1\).}
\label{tab:ngpt_angular_schedule}
\begin{tabular}{@{}lrrrrrr@{}}
\toprule
Parameter type & Peak ($^\circ$) & End ($^\circ$) & Warmup
& $\rho$ & $k$ & \texttt{equal\_angle} \\
\midrule
\texttt{input\_embeds}  & 0.70 & 0.00 & 0\% & 0.05 & 1.0 & 0 \\
\texttt{output\_embeds} & 0.70 & 0.00 & 0\% & 0.05 & 1.0 & 0 \\
\texttt{attn\_qkv}      & 0.48 & 0.00 & 5\% & 0.15 & 1.0 & 0 \\
\texttt{attn\_out}      & 0.48 & 0.00 & 5\% & 0.15 & 1.0 & 0 \\
\texttt{mamba\_inproj}  & 0.48 & 0.00 & 5\% & 0.15 & 1.0 & 0 \\
\texttt{mamba\_outproj} & 0.48 & 0.00 & 5\% & 0.15 & 1.0 & 0 \\
\texttt{router}         & 0.70 & 0.00 & 5\% & 0.15 & 1.0 & 0 \\
\texttt{routed\_fc1}    & 0.48 & 0.00 & 5\% & 0.15 & 1.0 & 0 \\
\texttt{routed\_fc2}    & 0.48 & 0.00 & 5\% & 0.15 & 1.0 & 0 \\
\texttt{shared\_fc1}    & 0.48 & 0.00 & 5\% & 0.15 & 1.0 & 0 \\
\texttt{shared\_fc2}    & 0.48 & 0.00 & 5\% & 0.15 & 1.0 & 0 \\
\texttt{suv}            & 0.03 & 0.00 & 5\% & 0.15 & 1.0 & 0 \\
\texttt{sqk}            & 0.10 & 0.00 & 5\% & 0.15 & 1.0 & 1 \\
\texttt{mamba\_norm}    & 0.10 & 0.00 & 5\% & 0.15 & 1.0 & 1 \\
\texttt{depth\_read}    & 0.10 & 0.00 & 5\% & 0.15 & 1.0 & 0 \\
\bottomrule
\end{tabular}
\end{table}

\begin{table}[t]
\centering
\small
\setlength{\tabcolsep}{5pt}
\caption{Scalar schedules used with the baseline angular learning rates.
Warmup is given as a percentage of training. $\rho$ is a hyperparameter of the log-annealing schedule.}
\label{tab:ngpt_scalar_schedule}
\begin{tabular}{@{}lrrrrr@{}}
\toprule
Parameter type & Peak & End & Warmup & $\rho$ \\
\midrule
\texttt{sz}                    & 0.32  & 0.00 & 5\% & 0.15 \\
\texttt{mamba\_alpha}          & 0.20  & 0.00 & 0\% & 0.05 \\
\texttt{attn\_alpha}           & 0.20  & 0.00 & 0\% & 0.05 \\
\texttt{mlp\_alpha}            & 0.20  & 0.00 & 0\% & 0.05 \\
\texttt{attn\_sqk\_gamma}      & 0.03  & 0.00 & 0\% & 0.05 \\
\texttt{moe\_router\_gamma}    & 0.010 & 0.00 & 0\% & 0.05 \\
\texttt{mamba\_dt\_bias}       & 0.005 & 0.00 & 5\% & 0.15 \\
\texttt{mamba\_dt\_scale}      & 0.005 & 0.00 & 5\% & 0.15 \\
\texttt{mamba\_A\_log}         & 0.005 & 0.00 & 5\% & 0.15 \\
\texttt{mamba\_D}              & 0.005 & 0.00 & 5\% & 0.15 \\
\texttt{mamba\_gamma}          & 0.005 & 0.00 & 5\% & 0.15 \\
\texttt{mamba\_conv1d\_weight} & 0.005 & 0.00 & 5\% & 0.15 \\
\texttt{mamba\_conv1d\_bias}   & 0.005 & 0.00 & 5\% & 0.15 \\
\bottomrule
\end{tabular}
\end{table}
\FloatBarrier

\FloatBarrier

\end{document}